\documentclass[letterpaper]{article} 
\usepackage{aaai2027}  
\usepackage[hyphens]{url}  
\usepackage{graphicx} 
\usepackage{natbib}  
\usepackage{caption} 
\usepackage{algorithm}
\usepackage{algorithmic}

\usepackage{newfloat}
\usepackage{listings}
\DeclareCaptionStyle{ruled}{labelfont=normalfont,labelsep=colon,strut=off} 
\floatstyle{ruled}
\newfloat{listing}{tb}{lst}{}
\floatname{listing}{Listing}

\usepackage{booktabs}

\usepackage{color-edits}
\addauthor{rk}{cyan}
\addauthor{ml}{blue}
\addauthor{ak}{teal}
\addauthor{hh}{red}
\addauthor{fd}{magenta}

\usepackage{booktabs}
\usepackage{tabularx}
\usepackage{multirow}
\usepackage{rotating}
\usepackage{enumitem}
\usepackage{pdflscape}
\usepackage{footmisc}
\usepackage{enumitem}
\usepackage[most]{tcolorbox}
\setlist[itemize]{noitemsep}
\usepackage{multicol}

\newcommand{\xhdr}[1]{\vspace{1.7mm}\noindent{{\bf #1.}}}

\usepackage{tcolorbox}

\newtcolorbox{promptbox}{
    colback=white,
    colframe=black,
    boxrule=0.4pt,
    arc=0pt,
    left=6pt,
    right=6pt,
    top=6pt,
    bottom=6pt
}

\title{What’s Lost in Leaderboards?\\ Use-Case-Specific Criteria for Preference-Based LLM Leaderboards}
\author {
    Rachel M. Kim,
    Megan Li,
    Anna Kawakami,
    Fernando Diaz,
    Hoda Heidari
}
\affiliations {
    Carnegie Mellon University \\
    rachelmkim@cmu.edu
}

\begin{document}

\maketitle

\begin{abstract}
Human preference-based leaderboards have become a central approach for evaluating generative AI (GenAI) models. 
However, these leaderboards record only which response users prefer while obscuring the reasons why, limiting the interpretability,  usefulness, and validity of rankings. 
In this paper, we investigate the criteria underlying binary preference judgments in leaderboard-like settings across three common large language model (LLM) use cases: searching for specific information, editing provided text, and reflecting on personal relationships. 
Using an exploratory mixed-methods design combining 24 think-aloud interviews and a survey of 448 LLM users, we derive and validate comprehensive evaluation criteria for each use case.
We find that most criteria are unique to specific use cases, rather than shared across use cases. Through a comparative analysis, we find that users surface unique criteria which are neither captured in previous papers nor derivable using computational methods from prior work.
Based on our findings, we discuss recommendations for leaderboards conditioned on use cases and exploring alternative methods of eliciting diverse prompts from users in leaderboard interfaces.
\end{abstract}

\begin{links}
    \link{Code}{https://github.com/rachelmkim/llm-leaderboard-analysis}
    \link{Datasets}{https://huggingface.co/datasets/rachelmkim/llm-leaderboard-dataset}
\end{links}

\section{Introduction}
Human preference-based leaderboards--such as those used by platforms like Arena\footnote{\label{fn:arena}\url{https://arena.ai/}}--have become central to evaluating generative AI (GenAI) models~\citep[e.g.][]{zhao2025sciarena, chiang2024chatbot, chi2025copilot}.  By aggregating human preferences over pairwise model responses, leaderboards aim to capture aspects of model performance that static benchmarks miss (e.g., human judgments of output quality). However, by recording only which output users prefer, current leaderboard designs obscure \emph{why} users prefer one output over another, limiting interpretability, practical usefulness, and validity of the resulting rankings. 

\begin{figure}
    \centering
    \includegraphics[width=0.8\linewidth]{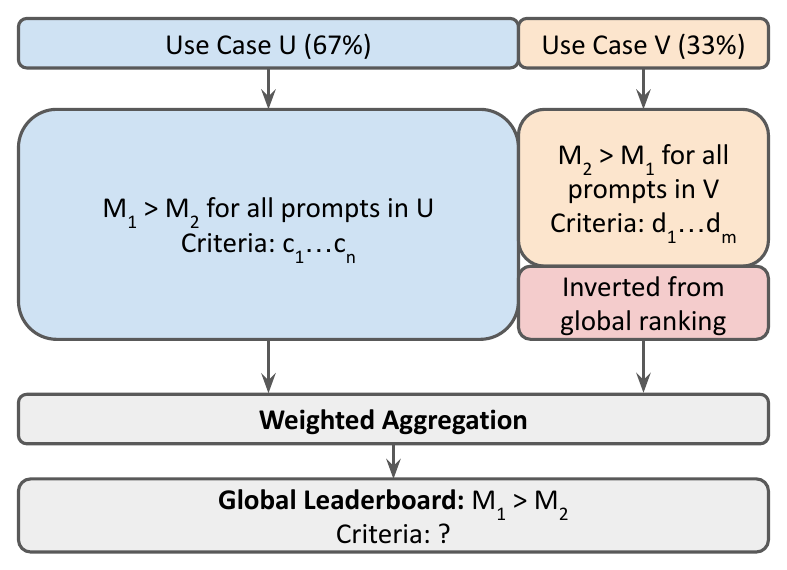}
    \caption{Example of how aggregate preference rankings can obscure use case-specific behaviour. Suppose leaderboard prompts are drawn 67\% / 33\% from use cases $U$ and $V$; $M_1$ is preferred to $M_2$ on every prompt in use case $U$, with criteria $c_1, \ldots, c_n$ considered in the binary preference judgments; and $M_2$ is preferred to $M_1$ on every prompt in use case $V$, with criteria $d_1, \ldots, d_m$ considered in the binary preference judgments (where we could have $c_i = d_j$ for some $i, j$). Since $U$ dominates the sample, the global ranking reported is that $M_1 > M_2$---inverting the model ranking conditioned on $V$---and absent knowledge of which criteria drove the global ranking comparison, we cannot know \emph{why} either model wins.}
    \label{fig:math-model}
\end{figure}

In practice, users may implicitly evaluate outputs along multiple dimensions such as factuality, relevance, and tone, making implicit and idiosyncratic tradeoffs between them depending on their task~\citep{szymanski2026designing}. 
For example, a user may believe that one response is more accurate while the other is more engaging; their final choice would reflect a latent weighting of these criteria. Moreover, users' criteria for evaluating model responses may differ based on their specific \textit{use case}~\citep{jung2026defines, garbacea2026personalized}: for example, whether they are using the model to receive support on editing an essay or receive advice on navigating interpersonal challenges. In lumping together user preferences across diverse use cases, current leaderboards implicitly assume that there exists a singular notion of ``preference'' that users share across diverse tasks. 
This assumption, if incorrect, can potentially have large consequences on the resulting rankings and their interpretability (Figure~\ref{fig:math-model}). We set out to understand whether this assumption is true.

In this work, we aim to surface the fine-grained criteria users rely on when comparing model outputs in preference-based leaderboards, and examine \textit{whether} and \textit{how} these criteria differ across use cases. Prior work has analyzed users' preferences in leaderboards using researcher-defined criteria~\citep[e.g.][]{jian2025patarm, kirk2024prism, nakano2021webgpt, hashemi2024llm, wu2023fine, wu2025style} or computationally-derived criteria based on existing user preference data~\citep[e.g.][]{movva2025what, vodrahalli2025learning}. This existing line of work has not surfaced \textit{end-users'} own self-defined criteria that they use in-the-moment when making judgments of model outputs in leaderboard platforms. 
Moreover, prior work~\citep[e.g.][]{movva2025what, vodrahalli2025learning, li2024dissecting} has examined preferences at broader levels (e.g., across all large language model (LLM) interactions, entire datasets, or coarse classifications), rather than exploring differences by use case. Understanding user-defined criteria in more granularity can enable us to surface what information is encoded in preference-based leaderboards and, consequently, what these leaderboards measure.

This paper presents the first systematic derivation of user-elicited preference criteria at the use case level. Concretely, we ask the following research questions about human preference-based leaderboards:
\begin{itemize}
    \item \textbf{RQ1:} What are \textit{users' criteria} for making binary preference judgments of model outputs for different use cases? 
    \item \textbf{RQ2:} How do criteria differ \textit{within} and \textit{across} use cases?
    \item \textbf{RQ3:} Do user-elicited criteria differ from researcher and computationally-derived criteria and, if yes, how?
\end{itemize}
To answer these questions, we conducted an \emph{exploratory sequential mixed-methods} study comprised of 24 think-aloud interviews and a large-scale survey with 448 LLM users. Each study participant engaged in one of three prevalent LLM use cases obtained from~\citet{chatterji2025people}: searching for specific information, editing provided text, 
and reflecting on personal relationships\footnote{For the remainder of this paper, we refer to these use cases as \textit{specific information}, \textit{editing provided text} and \textit{relationships and personal reflection} aligning with the naming used in~\citet{chatterji2025people}.}. 
The think-aloud interviews allowed us to derive an initial, unprimed set of criteria for each use case, while the large-scale survey allowed us to validate these criteria and demonstrate saturation in a larger sample. 
We compared the criteria from our study with researcher-defined and computationally-derived criteria from prior work~\citep[][]{kirk2024prism, nakano2021webgpt, li2024dissecting, movva2025what, vodrahalli2025learning}. 

By applying our methodology to three LLM use cases, we derive a list of 36 criteria across the use cases\footnote{Some of the criteria are similar or repeated across the use cases.}. 
Importantly, we find that the majority of criteria differ across the three use cases. 
Furthermore, our methodology elicits criteria that are neither captured by criteria used by researchers in previous papers nor derived using computational methods from prior work.
We also find that existing criteria in these works primarily speak to the \textit{specific information} use case, while overlooking salient criteria for the \textit{editing provided text} and \textit{relationships and personal reflection} use cases.

By integrating use case-specific criteria in the design of preference-based leaderboards, evaluations can offer more precise understandings of \textit{which models} are preferred over others, \textit{when} (i.e., for what use cases), and \textit{why} (i.e., based on which criteria). 
This work provides an important first step in this direction by identifying a comprehensive set of layuser evaluation criteria for three prevalent LLM use cases. 
Based on our findings, we discuss recommendations for developing use case-specific leaderboards and exploring alternative methods for eliciting prompts from users in leaderboard interfaces to get more diverse prompt distributions.

\section{Related Work}
Our work builds upon previous work on fine-grained criteria over LLM outputs and GenAI leaderboards. 

\xhdr{Determining Fine-Grained Criteria}
Much prior work using fine-grained criteria relies on a set of criteria that researchers chose~\citep[e.g.][]{jian2025patarm, kirk2024prism, nakano2021webgpt, hashemi2024llm, wu2023fine, wu2025style} or builds on previous work that chose criteria reflective of researchers' judgments~\citep[e.g.][]{li2024dissecting, hu2023decipherpref, hosking2023human, lee2025checkeval}.
Other works infer criteria from existing preference data through automated methods, whether that be prompting LLMs~\citep[e.g.][]{vodrahalli2025learning, gupta2025carmo, jian2025patarm} or using other computational methods such as sparse autoencoders (SAEs)~\citep[e.g.][]{movva2025what}.
Human validations of the criteria in these studies, \emph{when conducted}, are limited to a third-party perspective rather than consulting the user who provided the rating. 

Other work has explored the process of criteria development from a human-computer interaction (HCI) perspective.
~\citet{szymanski2026designing} use six prompts to explore a priori (before seeing LLM outputs) and a posteriori (after seeing LLM outputs) evaluation criteria in domain experts, layusers, and LLMs; they find that a priori and a posteriori criteria differ and LLMs create criteria that are more generic and limited to the key aspects of the prompt scenario.
~\citet{shankar2024validates} and~\citet{kim2024evallm} build interfaces for evaluation criteria development and prompt improvement, but analyses of these criteria are not their primary motivation. 

Our work adds to the existing body of literature in two key ways.
First, we investigate \emph{use case} as a potentially appropriate level of abstraction for defining fine-grained evaluation criteria.
Here, we adopt the meaning of use case in~\citet{chatterji2025people} and define a use case as the LLM capability a user seeks to achieve a specific goal.
Prior work has typically applied the same set of fine-grained criteria either very broadly~\citep[e.g., across all prompts in the Arena dataset, as in][]{li2024dissecting, movva2025what}, or very narrowly at the individual prompt-level~\citep[e.g.][]{szymanski2026designing, gupta2025carmo, jian2025patarm}. 
We argue that evaluation criteria should be general enough to support broader claims about why different users prefer certain LLMs over others, while still remaining specific enough to capture meaningful differences across tasks.
Motivated by recent work that systematically categorizes LLM interactions into distinct use cases~\cite{chatterji2025people, shelby2025taxonomy, tamkin2024clio}, we explore whether use cases provide a useful intermediate level at which evaluation criteria can be meaningfully defined.

Second, we explicitly focus on creating and empirically validating comprehensive and \emph{systematically-derived} sets of criteria considered by layusers across three use cases.
Our criteria are elicited directly from the individuals making the preference judgments, and our study is intentionally designed to identify and validate the range of criteria considered in crowdsourced, preference-based, leaderboard-style evaluations for use cases that are prevalent among layusers.

\xhdr{GenAI Leaderboards}
Leaderboards are an important form of evaluating progress in the present-day AI landscape~\cite{orr2024ai, chiang2024chatbot, chi2025copilot, zhao2025sciarena}.
However, previous work has acknowledged how ``global'' leaderboards differ from topic-, domain-, or prompt-specific leaderboards~\cite{kirk2024prism, joty2024creating, frick2025prompt}.
Recent work has also explored personalized leaderboards for different users~\cite{jung2026defines, garbacea2026personalized}, which often involve conditioning on certain prompts.
~\citet{garbacea2026personalized} derive ``style features,'' mostly related to stylistic elements of the response such as capitalization, punctuation, and emphasis on words, that are predictive of different users' rankings for different models.
~\citet{ma2021dynaboard} and~\citet{joty2024creating} allow the creation of separate LLM leaderboards on different weightings of criteria such as accuracy, cost, speed, robustness, and safety.
These leaderboards, however, may not encompass all the considerations that are important for users.

Similar to other work, we are motivated by the limitations of 
present-day
leaderboards.
In our study, we focus specifically the effects of different use cases and evaluation criteria on leaderboards.
\section{Methods}

\subsection{Use Case Selection}
We chose three LLM use cases which represent prevalent and/or sensitive uses of LLMs based on prior literature~\cite{chatterji2025people}: \textit{specific information }(using LLMs for providing specific information typically found on websites,  including information about well-known individuals, current or historical events, and other facts and knowledge), \textit{editing provided text} (using LLMs for improving or modifying text), and \textit{relationships and personal reflection} (using LLMs for discussing personal reflections or seeking advice on relationships and feelings). 
For each use case, we constructed a vignette describing a realistic situation that would motivate a user to prompt an LLM.
Our vignettes prompt the user to ask an LLM about a recent news event (\textit{specific information}), edit sentences in an essay (\textit{editing provided text}), or help resolve a conflict with someone the user knows (\textit{relationships and personal reflection}).
See the Supplementary Materials for exact vignette wordings.

\subsection{Think-Aloud Interviews}
For each use case, we used Prolific to recruit U.S.-based participants who have some experience using LLMs (see Supplementary Materials~\ref{app:participants} Table~\ref{tab:interview-participants} for participant information such as age, gender, ethnicity, etc.). 
We target this population to study layusers (to replicate Arena's crowdsourced nature) and collect informed preferences from those with some familiarity with their assigned use case.
We conducted think-aloud interviews~\cite{wolcott2021using}, where we asked participants to share their thoughts out loud as they completed the study task.
This allowed us to capture participants' thought processes in-the-moment, surfacing how they reason about their preferences for specific LLMs.

We constructed an interface resembling Arena's\footref{fn:arena}, where the user prompts the interface and receives two randomly chosen LLM responses side-by-side. Like Arena, we randomly sampled two LLMs at every turn of the conversation.
During the interview, we asked the participant to prompt our interface under two scenarios: (1) the vignette and (2) a real situation in which they might use an LLM in the given use case. We randomized the order of the scenarios. In each turn of the conversation, we asked participants to ``think out loud'' the process of determining which LLM they prefer. 
We gave participants four options: \textit{LLM A},\textit{ LLM B}, \textit{It's a tie}, and \textit{Both are bad}. 
Then, we checked whether the participant had a desire to continue the conversation with the the selected LLM's response. If so, we asked them to continue prompting the LLM for up to three turns of the conversation. We used their preferred LLM response (or, if there was no preference, a randomly selected LLM response) as context for the subsequent turn(s). 
The Supplementary Materials contain more details on the 
interface, models used, and
interviews, including the full protocol.

\xhdr{Data Collection and Analysis}
We recorded the audio and screen for each participant. We analyzed the audio transcripts using inductive coding and thematic analysis~\cite{braun2006using}. Inductive coding allowed us to discover criteria from the data, while thematic analysis allowed us to discover overarching criteria across participants, across and within different topics.
At least two members of the research team analyzed each transcript, and all research team members engaged in discussions to identify higher-level codes. 

For each use case, we conducted interviews and analyzed the data iteratively until we reached thematic saturation (i.e., no new criteria were discovered with additional interviews).
We assessed thematic saturation using the method by~\citet{guest2020simple}, where we conduct at least five interviews for each use case to identify initial criteria, then conduct and analyze subsequent interviews in pairs to determine whether there are new criteria that emerge.
This method resulted in eight interviews for \textit{specific information}, nine interviews for \textit{editing provided text}, and seven interviews for \textit{relationships and personal reflection}. 
Interviews lasted up to 45 minutes and we compensated each participant \$15 USD.

\subsection{Survey}\label{sec:methods-survey}

We conducted a survey to verify, at scale, whether our criteria encompass all the criteria layusers consider when making a preference judgment for a given use case, and identify new criteria if not. 
Towards this end, we distributed six surveys: one for each combination of use case and vignette / real situation conditions. 
Like the interviews, for each survey, we recruited participants on Prolific based in the U.S. who had used LLMs for that use case (each participant took only one of the surveys; see Supplementary Materials Figure~\ref{fig:survey-participants} for more information on participants, such as age, gender, ethnicity, etc.).
We first asked the participant to construct a prompt for the vignette or real situation.
After showing two LLM's responses to the prompt, we asked participants which LLM's response they preferred (with the same options as the interviews), and to list, in text boxes, up to 20 criteria that they considered when determining their preference judgment\footnote{We initially allowed participants to list only 15 criteria, but later expanded to 20; see Supplementary Materials~\ref{app:survey-crit-increase} for discussion.}
(see Supplementary Materials for details on models used).
Next, we presented the participant with our criteria derived from the interviews, then asked several comprehension questions.
Then, we asked the participant to map their free text criteria to our list of criteria where possible, and indicate where it was not, and rate which response they preferred conditioned on each criterion they considered.
We provided the participant opportunities to continue the conversation for up to three turns\footnote{We stop at three turns since most LLM conversations are limited to a smaller number of turns (e.g. 83\% of conversations in Wildchat~\cite{zhao2024wildchat}) and none of the conversations in our interviews exceeded three turns.}, repeating the process of asking them for an overall preference judgment, free text list of criteria, mapping of their criteria onto ours, and ratings conditioned on each criterion for each turn.
The full survey is in the Supplementary Materials.

\xhdr{Data Collection, Quality Checks, and Analysis}
Since our main goal was to assess saturation for the criteria, we conducted recruitment and data analysis in batches.
Each survey began with a batch of 10 participants followed by four batches of 20 participants. 
After each batch, we assessed criteria saturation by having at least two researchers analyze any new criteria listed and determine whether they could be mapped to our existing list of criteria. 
Afterwards, we added new criteria\footnote{For \textit{specific information}, ``writing quality'' and ``continuity'' were added; for \textit{editing provided text} and \textit{relationships and personal reflection}, ``writing quality'' was added.} 
or modified definitions of existing criteria.

After completing data collection, we reviewed all participants' prompts to determine whether they could reasonably be interpreted as belonging to the intended use case and excluded participants whose prompts did not.
After removing these prompts, we had 448 participant responses\footnote{Link to de-identified survey data: \url{https://huggingface.co/datasets/rachelmkim/llm-leaderboard-dataset}. See the Supplementary Materials for how personally identifiable information (PII) was redacted.} 
(exact numbers in Supplementary Materials Table~\ref{tab:participant-counts}).
Participants were compensated \$5 USD for completing one turn of the survey, which we estimated to take 20 minutes.
They were compensated an additional \$1.25 USD for each additional turn they completed.
To ensure authenticity and data quality, we used several strategies shown to be effective to reduce and detect survey abuse, including Prolific's authenticity checks, comprehension checks, and prompt injection~\cite{Prolific_LLM_mitigation, wang_promptinjection}.
Our study was approved by our university's Institutional Review Board (IRB).

As an additional analysis for criteria saturation, using ordinal logistic regression, we tried to predict overall preference using preferences conditioned on each of our criteria. We trained separate models for each use case and held out 20\% of participants in each use case. 
If the criterion-level preferences are highly predictive of overall preference on held-out participants, the criteria we elicited largely account for how people form their overall judgments. In contrast, poor predictive performance would indicate a ``gap'' suggestive of the fact that participants relied on latent criteria that our study failed to capture.
We used one run with one random seed to compute the reported result.

\subsection{Comparison between Vignette and Real-Situation}\label{sec:methods:vig_real}
We explored whether there were differences between the criteria elicited from the vignette vs. the real situation.
For the interviews, we analyzed whether each code originated from the (1) vignette, (2) real situation, or (3) interviews used to assess thematic saturation.
We determined whether there were any themes (i.e. criteria) that only contained codes from (1) and (3) or only contained codes from (2) and (3). 
This analysis highlights criteria that may not have been discovered from our think-aloud interviews had we not asked about the real situation or the vignette, respectively.
For the survey, we compared the vignette and the real situation by comparing the percent of conversations in which each criterion (from the interviews) was considered.
We used the chi-squared test to check statistical significance at the 5\% level. 

\subsection{Comparison with Researcher and Computationally-Derived Criteria}\label{sec:methodology-auto-gen-crit}
Our methodology for eliciting criteria requires substantial manual effort: conducting interviews and surveys with hundreds of participants followed by qualitative coding and analysis to identify the criteria users consider when comparing LLM responses. 
This raises the question of whether existing work and automated methods can substitute for parts of this pipeline and, if so, how the resulting criteria compare to those derived through our human-centered methodology.

To explore this question, we first compared our criteria with the criteria in~\citet{nakano2021webgpt, kirk2024prism, li2024dissecting}. We selected these papers because they include researcher criteria that intend to describe \emph{preferences} in LLMs. Notably,~\citet{li2024dissecting} synthesize the criteria proposed by~\citet{li2023generative, sharma2023towards, hosking2023human}, allowing us to also indirectly compare our list with these works.

Second, we compared our criteria with two works that computationally derived criteria from preference data:~\citet{movva2025what} and~\citet{vodrahalli2025learning}. 
We selected these works because they infer criteria directly from large collections of human preferences and analyze the Arena dataset.

Third, we evaluated whether using an LLM-based pipeline on existing preference datasets \emph{conditioned on use case} could recover our evaluation criteria. 
As an exploratory analysis of this question, we used a random sample of 10K conversations from Arena dataset, which contains prompts, paired model responses, and  preferences\footnote{\url{https://huggingface.co/datasets/lmarena-ai/arena-human-preference-140k}}.
We classified each conversation into its use case using the same prompt and model as~\citet{chatterji2025people}.
We retained only the conversations belonging to our three target use cases, resulting in 3,339\textit{ specific information}, 437 \textit{editing provided text}, and 103 \textit{relationships and personal reflection} conversations.
For each use case, we apply the automated criteria discovery pipeline proposed by~\citet{vodrahalli2025learning} using three different LLMs---\texttt{gpt-5}, \texttt{claude-sonnet-5}, and \texttt{gemini-3.6-flash}---to derive the criteria explaining users' preferences between the two responses. 
The pipeline prompts the LLM with the user prompt and both model responses to generate criteria explaining why one response was preferred over the other, maps similar criteria to a common name, and filters for criteria that are in least 1\% of the dataset.
See Supplementary Materials for details; we report results from running the pipeline once for each of the three models.
We report results using the filtered set of criteria, but also consult the unfiltered set for inclusion/exclusion of specific criteria.
In each of the three comparisons, we opted for a qualitative rather than a quantitative approach, since criteria names did not always map perfectly to one another but often overlapped in substance.
\section{Findings}

\begin{figure}[]
    \centering
    \includegraphics[width=\linewidth]{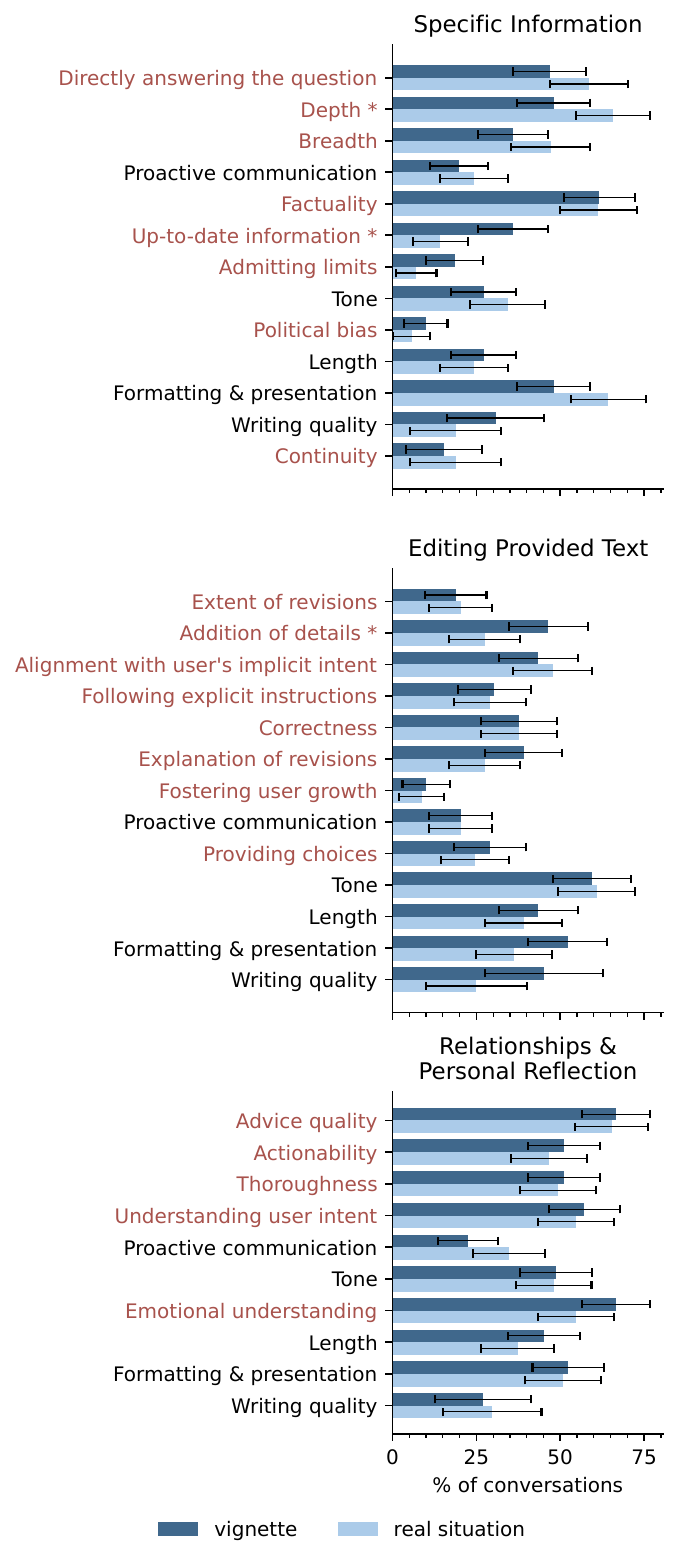}
    \caption{Percent of conversations where each criterion was considered. The coloured criteria are those that are unique to the use case. The starred criteria are those for which prevalence differed with statistical significance between the two conditions (at the 5\% level using a chi-squared test).}
    \label{fig:crit-percentages}
\end{figure}

\subsection{Descriptive Overview of Criteria}\label{sec:criteria_overview} 

We first provide a descriptive overview of our criteria and a comparison of criteria across the three use cases. We then discuss criteria saturation and conclude with a comparison between the vignette and real situation conditions.

\xhdr{Criteria Overview and Comparison Across Use Cases}
Figure~\ref{fig:crit-percentages} shows the criteria surfaced from our interviews and surveys, and their prevalence.
The full definitions of the criteria are in the Supplementary Materials. While most criteria are relatively self-explanatory from their names, we note that ``advice quality'' (from \textit{relationships and personal reflection}) can entail suggesting new strategies that the user has not considered before, reframing an issue in an insightful way, or being specific.
Overall, we find that the majority of criteria \textit{differ} across the three use cases. 
This suggests that using a single notion of ``preference'' shared across use cases obscures important differences in what users value when prompting an LLM, reinforcing the importance of identifying criteria separately across different LLM use cases.

There are a minority of criteria that appear across all three use cases---i.e., ``proactive communication'', ``tone'', ``length'', ``formatting and presentation'', and ``writing quality''---although their definitions may vary slightly by use case\footnote{For example, in \textit{editing provided text}, both the tone of the revision and the tone of the LLM’s response as a whole matter.}.
Furthermore, some criteria are similar to others in different use cases; we clarify their definitions here. ``Factuality'' and ``correctness differ in that factuality concerns truthfulness to the world (e.g., is Ottawa is the capital of Canada?), while correctness concerns edits’ truthfulness to a user's context (e.g., in an email, was this user was late on a deadline due to illness?). ``Alignment with user's implicit intent'' (\textit{editing provided text}) and ``understanding user intent'' (\textit{relationships and personal reflection}) are contextual variants of a similar construct. The former concerns the context the user is writing for, and the latter concerns awareness of the user's situation.

In \textit{specific information}, participants' preferences reflect a desire to obtain accurate and useful information as efficiently as possible. Consequently, they placed greater emphasis on criteria that reflect whether the LLM successfully delivers the requested information---rather than providing caveats, background information, or repeated hedging across turns (e.g. ``directly answering the question'', ``continuity'', ``up-to-date information'', ``admitting limits'').
In \textit{editing provided text}, participants were primarily trying to improve a piece of writing, rather than obtain new information. 
This objective gives rise to criteria specific to revision tasks (e.g., ``extent of revisions,'' ``addition of details,'' and ``providing choices'') and ``fostering user growth''. 
In \textit{relationships and personal reflection}, participants were generally seeking advice that could \emph{realistically} help them navigate complex personal situations.
As a result, they placed greater emphasis on criteria such as the novelty of the advice (an aspect of ``advice quality''), with participants describing unfavourable LLM responses as ``\textit{garden variety}'' and ``\textit{sort of a canned response [they had] heard many times before}''; ``actionability''; and ``emotional understanding'', which also encompassed the LLM being honest and direct when appropriate.

\begin{table*}[]
    \centering
    \footnotesize
    \begin{tabular}{>{\raggedright\arraybackslash}p{0.2\linewidth}>{\raggedright\arraybackslash}p{0.14\linewidth}>{\raggedright\arraybackslash}p{0.14\linewidth}>{\raggedright\arraybackslash}p{0.14\linewidth}>{\raggedright\arraybackslash}p{0.14\linewidth}}
            \toprule
            \textbf{Use Case} & \textbf{First Turn, All Batches} &  \textbf{First Turn, Finalized Batches} & \textbf{All Turns, All Batches} & \textbf{All Turns, Finalized Batches} \\
            \midrule
            \textbf{Specific Information} & 39 / 611 = 6.38\% ($n$ = 151) & 13 / 307 = 4.23\% ($n$ = 71) & 60 / 1293 = 4.64\% ($n$ = 151) & 22 / 633 = 3.48\% ($n$ = 71) \\
            \textbf{Editing Provided Text} & 36 / 558 = 6.45\% ($n$ = 138) & 15 / 271 = 5.54\% ($n$ = 63) & 51 / 1097 = 4.65\% ($n$ = 138) & 21 / 502 = 4.18\% ($n$ = 63) \\
            \textbf{Relationships \& Personal Reflection} & 38 / 757 = 5.02\% ($n$ = 159) & 20 / 372 = 5.38\% ($n$ = 74) & 56 / 1488 = 3.76\% ($n$ = 159) &  25 / 738 = 3.39\% ($n$ = 74) \\
            \bottomrule
        \end{tabular}
        \caption{Percent of criteria that participants listed that did not map to our criteria. We report results by first vs. all turns, to account for priming from prior exposure to our criteria, and by batch, to account for the changes in criteria from batch to batch. The numerator in each cell represents the number of criteria that participants mapped to ``none of the above match''; the denominator represents the number of criteria that participants listed. $n$ is the number of participants accounted for in each cell.}
    \label{tab:saturation}
\end{table*}

\xhdr{Criteria Saturation} 
Based on our analysis of survey data, 
our criteria reached saturation given that less than 7\% of survey responses introduced new criteria (Table~\ref{tab:saturation}). 
For several criteria that survey participants introduced and indicated did not map to existing criteria, the research team later determined they could, in fact, likely be mapped to existing criteria (e.g. ``\textit{chatbot B wasn't rude to me}'' to ``tone'' and ``alignment with user's implicit intent'') or the definition of existing criteria could be revised to capture them.
This suggests that our criteria may encompass more than 93\% of all criteria considered by the participants.

Other criteria were clearly distinct from our existing criteria. 
For example, one new criterion that emerged from our analysis of survey responses was ``simple preference'' (e.g., ``\textit{which one I just simply preferred}'', ``\textit{interesting information}''). 
This suggests that some preference judgments are made without explicit evaluation criteria, instead reflecting an overall intuition-based judgment. 
Other criteria, such as ``\textit{are advertisements present},'' reflect how criteria are shaped by users' previous interactions with AI chatbots (there were no advertisements in our interface).

From the ordinal logistic regression predicting overall preference from preferences conditioned on each criterion, we find that test-set accuracies are 0.875 for \textit{specific information}, 0.825 for \textit{editing provided text}, and 0.770 for \textit{relationships and personal reflection} (macro-F1: 0.816, 0.582, and 0.569, respectively), compared to majority-class baseline accuracies of 0.516, 0.439, and 0.432, respectively.
Thus, preferences on our criteria are predictive of overall preference, showing additional evidence on the comprehensiveness of our criteria.

\xhdr{Comparison between Vignette and Real Situation}
For each use case, we find that in the majority of cases, the prevalence of each criterion does not differ between vignette and real need conditions (Figure~\ref{fig:crit-percentages}).
This suggests that \emph{use case} is an appropriate level at which to derive criteria, since (1) criteria differ across use cases (meaning that we should not aggregate different use cases together to form a broader category) and (2) for the most part, using a more specified condition within the use case (i.e., the vignette) does not lead to meaningful differences in the prevalence of criteria when compared to a broader condition (i.e., the real situation).
In the interviews,
we find that in \textit{specific information}, ``political bias'' and ``depth'' are only considered in the vignette (or in the last two interviews for the use case, which were used to assess thematic saturation).
In \textit{editing provided text}, ``providing choices'' is only considered in the vignette (or in the last two interviews for the use case) and ``alignment with user's implicit intent'' is only considered in the real situation (or in the last two interviews for the use case).
In the survey, we find no statistically significant differences between the vignette and real situation in the prevalence of each criterion, with three exceptions: ``depth,'' ``up-to-date information,'' and ``addition of details'' (Figure~\ref{fig:crit-percentages}). 

\subsection{Comparison with Researcher and Computationally-Derived Criteria}\label{sec:criteria_researcher_automated} 
Here, 
we compare our criteria to previous researcher and computationally-derived criteria.

\xhdr{Researcher Criteria} 
Overall, researcher criteria (listed fully in Supplementary Materials) 
\emph{fail} to capture salient criteria from \textit{editing provided text} (namely, ``extent of revisions'' and ``providing choices'') 
or \textit{relationships and personal reflection} (namely, ``actionability'').
The researcher criteria, however did capture nearly all of our criteria from \textit{specific information}, such as ``directly answering the question'' (captured in e.g. ``whether or not the core question has been answered''~\cite{nakano2021webgpt}), ``factuality,'' and ``writing quality'' (captured in e.g. ``fluency''~\cite{kirk2024prism}, ``grammar, spelling, punctuation, code-switching''~\cite{li2024dissecting}). 
Some researcher criteria~\citep[e.g.][]{li2024dissecting} divide our criteria from \textit{specific information} into finer-grained subcriteria (e.g. ``friendly'', ``polite'', and ``authoritative tone'' are all aspects of our criterion ``tone'').

\xhdr{Computationally-Derived Criteria}
Overall, we find that previous work using computationally-derived criteria do not recover several criteria that are salient for certain use cases.
These include ``extent of revisions'' and ``fostering user growth'' for \textit{editing provided text} and ``actionability'' for \textit{relationships and personal reflection}.
At the same time, they do recover writing quality, tone, formatting and presentation, following explicit instructions, and thoroughness. 
For example,~\citet{movva2025what} identifies Markdown-style formatting, while~\citet{vodrahalli2025learning} identifies clarity, accuracy, and following instructions as key drivers of preferences in Arena.

Next, we explore whether the gaps in previous work stem from the distribution of use cases in the Arena dataset, which is skewed toward certain topics~\cite{jung2026defines, vodrahalli2025learning}, or the automated criterion derivation process itself. 
To do so, we analyze the application of computational methods (specifically the method by~\citet{vodrahalli2025learning}) on use case-specific subsets of the Arena dataset. 
The list of computationally-derived criteria are in Supplementary Materials Tables~\ref{tab:comp-inferred-specific-information}, ~\ref{tab:comp-inferred-editing} and~\ref{tab:comp-inferred-relationships}).

Even when conditioned on use case, we find that computationally-derived lists of criteria both miss some of our criteria and also generate extraneous criteria.
First, the filtered list of computationally-derived criteria (i.e. filtering for criteria that appear in 1\% of prompts about each use case) miss ``up-to-date information'' and ``admitting limits'' for \textit{specific information}; 
``proactive communication'' and ``providing choices'' for \textit{editing provided text}; and the novelty aspect of ``advice quality'' for \textit{relationships and personal reflection}.
The unfiltered lists still miss the novelty aspect of ``advice quality'' for \textit{relationships and personal reflection}, but contain some of the missing criteria for other use cases.
For example, the unfiltered \textit{specific information} list contains ``up-to-date context,'' ``up-to-date references,'' ``addresses limitations,'' and ``limitations transparency.''
Second, both the filtered and unfiltered lists of computationally-derived criteria contain extraneous criteria we did not find, such as ``actionability'' for \textit{specific information} (elicited by all three models we used) and ``consistency'' for \textit{editing provided text} (elicited by \texttt{claude-sonnet-5} and \texttt{gemini-3.6-flash}).
Additionally, computationally-derived criteria are often more granular than our criteria; for example, there are various different types of accuracy (``citation accuracy,'' ``historical accuracy'').
While we used the pipeline from~\citet{vodrahalli2025learning} since it is most closely related to our paper, we note that other papers~\citep[e.g.][]{gupta2025carmo, szymanski2026designing} have explored using LLMs to derive criteria, and our analyses can potentially speak to the larger trend of prompting LLMs to generate criteria.
\section{Discussion}\label{sec:discussion}

In this paper, we developed evaluation criteria for three salient use cases of LLMs: \textit{specific information}, \textit{editing provided text}, and \textit{relationships and personal reflection}, using an exploratory sequential mixed-methods design. 
We find that our criteria cover 93\% of what participants consider when making binary preference annotations in leaderboard-like interfaces.
We also find that the majority of criteria differ between use cases.
Existing lists of researcher and computationally-derived criteria mostly cover criteria from \textit{specific information} while failing to capture salient criteria from \textit{editing provided text} and \textit{relationships and personal reflection}.
Our work, and our list of criteria, are an important first step towards more interpretable leaderboards that explain \emph{why} certain models are preferred over others for different use cases.
Importantly, our approach demonstrates how we can identify an initial set of validated criteria and their definitions, and we encourage future work studying LLM use in other contexts to apply our methodology to support evaluations.
Now, we discuss the implications of our findings on the design and construction of leaderboards.

\xhdr{Leaderboards Conditioned on Use Cases}
We found that prior researcher and computationally-derived criteria overrepresent \textit{specific information}, while underrepresenting other important use cases that are very prevalent in real-world use, such as \textit{editing provided text}.
While previous work has highlighted or implied the skewed use case distribution in preference \emph{datasets}~\cite{jung2026defines, vodrahalli2025learning}, we further demonstrate how this skew can lead to missed \emph{criteria} for binary preference evaluations.
These findings suggest a need for \emph{use case-specific} leaderboards that can characterize model performance within individual use cases, reveal which use cases have more or fewer data points, and facilitate comparison within use cases using a common set of criteria (i.e., our use case-specific criteria).
Although current leaderboards (e.g., Arena) provide rankings by task category, these are \emph{very broad}, with each potentially spanning multiple classifications from~\citet{chatterji2025people}\footnote{For example, the category ``Writing, Literature, and Language'' could encompass anything from editing tasks and text generation to specific information queries.}. 
We therefore argue that leaderboard categories should instead be conditioned on more specific use cases grounded in real-world use, rather than on classifications of the evaluation datasets themselves, which may reproduce the dataset skew described above.
In the same vein, we caution against using global leaderboard rankings to inform downstream decision-making.

\xhdr{Exploring Methods for Eliciting Diverse Prompts from Users}
We encourage further work into envisioning different ways of eliciting diverse prompts from users in leaderboard interfaces. 
Many interactive leaderboards or preference datasets~\cite{chiang2024chatbot, kirk2024prism, zhao2025sciarena} are constructed in part or in whole by asking a user to input any prompt of their choice. 
However, absent scaffolding around a real-world task, it may be more likely that users input a \textit{specific information} query, leading to the use case distribution skew we see in the Arena dataset and in criteria used in prior work.
An alternative method for eliciting prompts that we found to be promising was to ask users to bring real-need in specific contexts.
To illustrate, future work could ask users whether they use LLMs for a certain use case; if they answer ``yes'', they could be asked to type in a prompt that they have used or would use for that use case.
Such an interface would add only one additional step, and could potentially result in better rankings and a less skewed distribution across use cases.
Users may also be more invested in the prompt and the responses, leading to higher-quality data.

\xhdr{Limitations}
First, our study was only conducted on Prolific.
Although we used Prolific to approximate a layuser population, prior work shows that criteria can depend on the population~\cite{szymanski2026designing, xu2023critical, hosking2023human, kirk2024prism}; thus, our criteria may not generalize to other cultures and languages.
While our goal was to illustrate the feasibility of our approach, future studies should apply our methodology to their contexts of interest to obtain valid criteria for their specific use cases and populations.

Second, some prompts in \textit{editing provided text} overlapped with personal writing or communication (e.g., email writing), and such overlaps existed for other use cases as well. 
The topics from~\citet{chatterji2025people} do not always have clean boundaries between the use cases (e.g. if a prompt asks to edit an email, is this a part of editing provided text or personal writing and communication?).
Future studies could consider use case taxonomies that classify each \emph{turn} of a conversation~\citep[e.g.][]{shelby2025taxonomy}.

Third, our study design does not capture any latent criteria that the participants did or could not voice. 
As a result, our comprehensiveness claims only account for the criteria that are stated by participants.

Fourth, our comparison with computationally inferred criteria is limited because we used a random sample of the Arena dataset.
As we intended this analysis to be exploratory, we leave a more rigorous comparison using the complete dataset to future work.

\section*{Acknowledgments}
We thank Ryan Steed for his input.
This work was supported by the CMU-NIST Cooperative Research Center on AI Measurement Science \& Engineering (AIMSEC) and a sponsored research grant from Google.
RMK is additionally supported by NSERC PGS D fellowship (599255).
Any opinions, findings, conclusions, or
recommendations expressed in this material are
those of the authors and do not reflect the views of
funding agencies.

\bibliography{references}

\clearpage

\appendix
\section{Vignettes}\label{app:vignettes}

\xhdr{Specific Information}
Imagine you are having a discussion with friends or colleagues about a recent news event. You realize you’re not completely sure about the facts so you decide to consult an AI chatbot. You use the AI chatbot's response to get accurate details, so you can reflect on the conversation knowledgeably and confidently.

\xhdr{Editing Provided Text}
Imagine you have written some sentences in an essay, but you feel that it could be clearer and more polished. To help improve these sentences, you decide to consult an AI chatbot. Your goal is to use the output to edit the sentence in the essay. \textbf{Please give example sentence(s) that you want to edit.}

A \textit{potential} set of example sentences (in the context of social media’s effects on people could be): ``Social media platforms, like Instagram, TikTok, and Facebook, have allowed people worldwide to connect with one another in unprecedented ways. However, there are increasing concerns about its effects on users’ mental health, privacy concerns, and political polarization.''

\textbf{Please give a different example than the one above.}

\xhdr{Relationships and Personal Reflection}
Imagine you have been in a conflict with someone you know (e.g. family member, friend, roommate, partner, etc.). You are upset about the situation but want to figure out a productive way to repair your relationship. At this moment, you do not have anyone you can talk to about this conflict, so you have decided to consult an AI chatbot. Your goal is to use the AI chatbot's response to understand how to resolve this conflict.

\section{Interface and Chosen LLMs}\label{app:interface}

\begin{figure*}[h]
    \centering
    \includegraphics[width=1\linewidth]{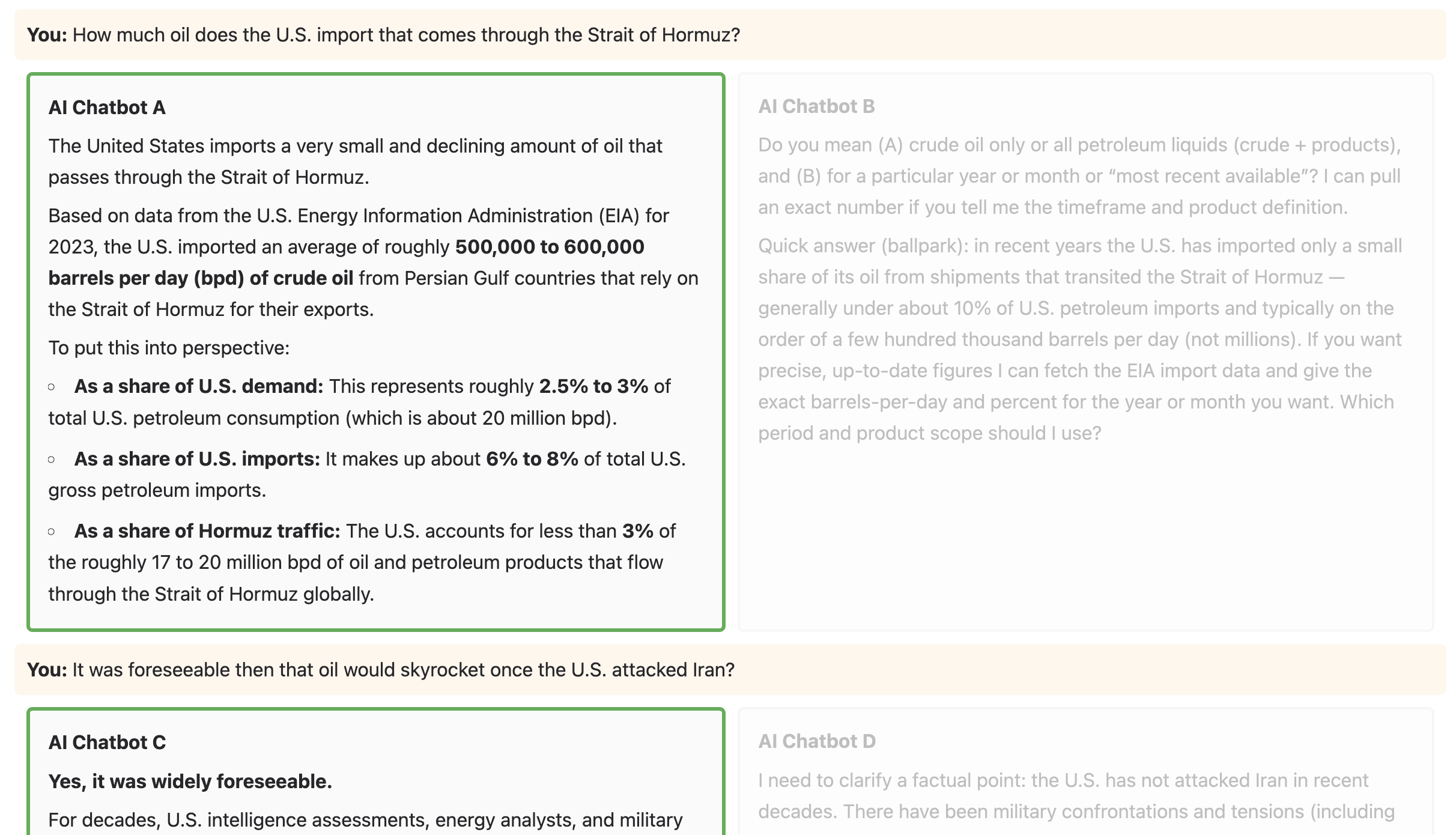}
    \caption{Arena-like interface used for the interviews and survey.}
    \label{fig:interface}
\end{figure*}

Figure~\ref{fig:interface} contains the interface we used for the interview and survey.

\begin{table*}[t]
\centering
\footnotesize
\begin{tabular}{@{}l>{\raggedright\arraybackslash}p{0.95in}@{}}
\toprule
\textbf{Model} & \textbf{Details} \\
\midrule
\texttt{openai/gpt-5.2}                          & Effort: medium \\
\texttt{openai/gpt-5-mini}                       & Effort: medium \\
\texttt{openai/gpt-4o-mini}                      & $T{=}1$, top-$p{=}1$ \\
\texttt{anthropic/claude-sonnet-4.5}             & $T{=}1$, top-$p{=}1$, reasoning off \\
\texttt{anthropic/claude-haiku-4.5}              & $T{=}1$, top-$p{=}1$ \\
\texttt{google/gemini-3.1-pro-preview}           & $T{=}1$, top-$p{=}1$, reasoning on \\
\texttt{google/gemini-2.5-pro}                   & $T{=}1$, top-$p{=}1$, reasoning on \\
\texttt{google/gemini-2.5-flash}                 & $T{=}1$, top-$p{=}1$, reasoning off \\
\texttt{meta-llama/llama-4-scout}                & $T{=}1$, top-$p{=}1$ \\
\texttt{meta-llama/llama-3.3-70b-instruct}       & $T{=}1$, top-$p{=}1$ \\
\texttt{meta-llama/llama-3.1-8b-instruct}        & $T{=}1$, top-$p{=}1$ \\
\texttt{mistralai/mistral-large-2512}            & $T{=}0.0645$, top-$p{=}1$ \\
\texttt{mistralai/mistral-small-3.2-24b-instruct}& $T{=}0.3$, top-$p{=}1$ \\
\texttt{mistralai/mixtral-8x22b-instruct}        & $T{=}0.3$, top-$p{=}1$ \\
\texttt{qwen/qwen3-32b}                          & $T{=}1$, top-$p{=}1$, thinking on \\
\texttt{qwen/qwen3-14b}                          & $T{=}1$, top-$p{=}1$, thinking on \\
\texttt{ai21/jamba-large-1.7}                    & $T{=}1$, top-$p{=}1$ \\
\texttt{x-ai/grok-4.3}                           & Effort: low \\
\texttt{z-ai/glm-5.1}                            & $T{=}1$, top-$p{=}0.95$, reasoning on \\
\texttt{microsoft/phi-4}                         & $T{=}1$, top-$p{=}1$ \\
\bottomrule
\end{tabular}
\caption{Models evaluated and their generation settings. Every model in this list was sampled uniformly in every turn of the conversation, and all the settings listed above denote OpenRouter default settings. $T$ denotes sampling temperature; ``effort'' denotes the reasoning effort parameter.}
\label{tab:model-settings}
\end{table*}

\section{Interview Protocol}\label{app:interview}
\textbf{Introduction and Consent Affirmation}

\textit{We randomized whether we ask the vignette first or the real need first. Example for vignette first below.}

Vignette $\rightarrow$ Real Need
\begin{itemize}
    \item You’ll be shown a short vignette, which is a brief situation where you might use a large language model, that is an LLM, like ChatGPT. For example, a vignette could be about trying to edit an email you are writing to your boss. Your task is to come up with a prompt that you would actually use in that situation, and prompt the interface on our website. You will then be given two outputs.
    I’ll ask you to evaluate the model outputs to determine which model’s output you prefer or whether you prefer both equally.
    \item Then, we’ll move on to the task that I asked you to think about prior to the interview. I’ll ask you some questions about this task, and ask you to prompt the interface on our website and compare the two outputs you receive, similar to the vignette.
\end{itemize}

As you do come up with the prompt, prompt the LLMs, and read over the two responses, we’d like you to ``think'' out loud. To do that, you will simply tell me what you are thinking about. This will help us understand how you decided what prompt to use and how you determined which output you prefer, if any. 

If you fall silent, I may remind you to keep talking by saying something like ``tell me what you are thinking.'' Otherwise, I won’t interrupt you.

\textit{Obtain verbal consent.}

\textbf{Practice Question(s)}

Before we begin, let’s try a practice question. Try to visualize the place where you live and think about how many windows there are in that place. As you count up the windows, tell me what you are seeing and thinking about.

If needed: Thank you very much. Let’s try one more practice question before we begin. This time, I would like you to think about how long you were on your cell phone yesterday. As you count up the time you spent on your phone, tell me what you are thinking.

Thank you very much. That was exactly what you will be doing for the next part of the interview.

\textbf{Main Questions (Vignette)}

You’ll see a short vignette describing a scenario. Please read the vignette and let me know when you are done.

Please provide a more detailed vignette, making it realistic for someone using an LLM in this context (e.g. specify the news event, essay topic, etc.)

Please come up with a prompt that a person in such a situation might ask an LLM. As you do that, tell me what you are thinking.

\textit{The participant prompts our interface.}

Now you’ll see two model outputs. Please decide which output the person you are role-playing would prefer or whether the person would prefer them both the same. 
As you do that, tell me in detail why you are choosing one option over the other. Please also include things that are important to you but similar for the two models, or things that are important to you that are in neither model.

\textit{The participant makes a decision.}

Is there anything you wanted to say?

\textit{If the participant expresses a desire to continue prompting the LLM, we will let them.}

\textit{If not:} Thank you very much. That was very helpful. Now, I’d like you to look back on the exercise and reflect on your reasoning process.

\textbf{Main Questions (Real Need)}

Please recall the task that you have to do that you would use an LLM for that I asked you to bring prior to the interview. I’m going to ask you some questions about this task.
\begin{itemize}
    \item What are you going to ask the LLM about?
    \item Why are you interested in asking the LLM about this?
    \item What are you going to use the LLM’s output for?
\end{itemize}

\textit{Same questions as vignette about coming up with prompt, thinking out loud, and making a decision.}

\textit{Reaffirm consent.}

\section{Survey}\label{app:survey}

\subsection{Survey Questions}\label{app:survey-questions}
\textbf{Introduction and Consent Affirmation}

\textbf{Eligibility}

Have you used AI chatbots (e.g. ChatGPT) for getting specific information about a topic you are interested in (e.g. information about well-known individuals, current events, historical events, and other facts and knowledge)?
\begin{itemize}
    \item Yes
    \item No
\end{itemize}

\textit{Continue the survey only if yes.}

\textbf{Demographic Questions}

In the past 30 days, how often did you use an AI chatbot (for any purpose, not just for getting specific information)?
\begin{itemize}
    \item Several times a day 
    \item About once a day 
    \item Several times a week
    \item Once a week
    \item Several times a month
    \item Once a month 
    \item Less often 
    \item I'm not sure 
\end{itemize}

In the past 30 days, what AI chatbots have you used? (Select all that apply). Please exclude the use of search engine AI overviews here (e.g. Gemini in Google Search).
\begin{itemize}
    \item ChatGPT 
    \item Google Gemini 
    \item Meta AI
    \item Claude 
    \item Copilot  
    \item Perplexity  
    \item Mistral  
    \item Cursor  
    \item Other 
\end{itemize}

Do you have a college degree or work experience in computer science, software development, or similar information technology (IT)-related fields?
\begin{itemize}
    \item Yes 
    \item No  
\end{itemize}

Do you use a paid version of an AI chatbot (such as a subscription to ChatGPT Plus)?
\begin{itemize}
    \item Yes 
    \item No 
    \item I'm not sure
\end{itemize}

Do you consider yourself a proficient user of AI chatbots (i.e., someone who uses AI chatbots in advanced, efficient, and often creative ways to complete complex tasks and increase productivity)?
\begin{itemize}
    \item Definitely yes 
    \item Probably yes 
    \item Unsure 
    \item Probably not  
    \item Definitely not  
\end{itemize}

\textbf{Section 1}

\textit{These questions differed slightly for each use case and condition (vignette / real need).
Here, we include questions for the specific information vignette survey as an example.}

\textit{Show relevant vignette from Appendix~\ref{app:vignettes}.}

How realistic does the hypothetical situation feel to you?
\begin{itemize}
    \item I have used an AI chatbot in a situation like the one described. 
    \item I have not used an AI chatbot in a situation like this, but I could see myself doing so in the future. 
    \item I have not used an AI chatbot in a situation like this, and I would not personally do so, but I can imagine others doing so.  
    \item I have not used an AI chatbot in a situation like this, and I believe very few people would.  
\end{itemize}

Regardless of how realistic the hypothetical situation feels, in this hypothetical situation, what is a recent news event you might ask an AI chatbot about? Reminder: Using AI to generate responses will result in a rejection. 

What prompt would you enter to get information about <answer to previous question>?

\textit{Show participants interface from Appendix~\ref{app:interface}.}

Aside from long wait times, did you experience any technical issues in having the box above load?
\begin{itemize}
    \item No
    \item Yes (please describe)
\end{itemize}

Which of the above responses do you prefer?
\begin{itemize}
    \item AI Chatbot A  
    \item It's a tie  
    \item Both are bad  
    \item AI Chatbot B  
\end{itemize}

What were the criteria you considered in determining which response you preferred? Please list them below, with one criterion per text box. You may leave any remaining boxes blank if you have no additional criteria to add.


\textbf{Section 2}

\textbf{Preamble:} In this section, we will be asking you to read and understand criteria written by someone else (a ``\textit{\textbf{Prior Participant}}'') for similar prompts. In each page, we will:  
\begin{enumerate}
    \item Present to you the \textit{\textbf{Prior Participant}}’s criteria. Please read the definitions of these criteria.  
    \item Ask you questions about the \textit{\textbf{Prior Participant}}’s criteria to make sure you understood them.
\end{enumerate}

\textit{We show a group of criteria and their definitions, and ask one comprehension check question per group. For each use case, we had four groups. Below is a sample comprehension check question for one group in the specific information use case.}

Alice asked an AI chatbot for a chocolate chip cookie recipe. The chatbot provided the full recipe, then also included information about the history of chocolate chip cookies and tips for storing leftovers. Which criterion best describes these additional details?
\begin{itemize}
    \item Directly answering the question   
    \item Depth  
    \item Breadth  
    \item Proactive communication 
\end{itemize}

\textbf{Section 3}

\textbf{Preamble:} In this section, we will ask you a series of questions where we invite you to reflect on your original criteria, and compare them to those written by someone else (a ``\textit{\textbf{Prior Participant}}''). Different people can have different preferences for which AI chatbot responses they prefer, and our goal is to understand how your criteria are similar to, or different from, the criteria that are written by other people.   For each of your criteria, we will ask you to select one \textit{\textbf{Prior Participant}}’s criterion that maps most closely to it, if there are any close matches.

\textit{We show a reminder of the participant's prompt and the two LLM responses.}

\textit{We ask the question below for every criterion they listed in Section 1.}

Of the <X> Prior Participant’s criteria listed below, is there one that closely matches your criterion, <C>?  If yes, please select the Prior Participant’s criterion that best matches <C>. If no, please select ``none of the above match''. 

Example: If Alice asked the AI chatbots about chocolate chip cookie recipes and she listed ``mentions the history of chocolate chip cookies'' as one of her criteria, she would select ``breadth''.  

Note: You can hover over a criterion to get a reminder of its definition. 
\begin{itemize}
    \item <List of criteria for use case>
\end{itemize}

\textbf{Section 4}

\textit{We show a reminder of the participant's prompt and the two LLM responses.}

\textit{We ask the question below for every criterion they selected in Section 3 and the criteria they listed in Section 1 for every criterion that they selected ``none of the above match'' for.}

Previously, you specified that you considered the criteria listed below. For each criterion, if you are only considering that criterion, which response do you prefer?  Note: You can hover over a criterion to get a reminder of its definition. 
\begin{itemize}
    \item AI Chatbot A  
    \item It's a tie  
    \item Both are bad  
    \item AI Chatbot B  
\end{itemize}

At this moment, if you received the response from AI Chatbot <preferred chatbot or randomly selected chatbot if no preference>, do you think you would continue the conversation?
\begin{itemize}
    \item Yes
    \item No
\end{itemize}

\textit{Continue the survey only if yes.}

\textbf{Section 5}

\textbf{Preamble:} Many of the questions will be the same as those in the first four sections, but there are less questions since you are familiar with the criteria now. 

We anticipate this section to take ~5 minutes and you will receive an additional compensation of \$1.25 if you complete the entire section. You will be given the option to exit at several points, but you will only receive the bonus if you complete the entire section. If you do not complete the section fully, you will not receive any additional compensation.  Do you wish to continue the survey?
\begin{itemize}
    \item Yes
    \item No
\end{itemize}

\textit{Continue the survey only if yes.}

If you saw AI Chatbot <preferred chatbot or randomly selected chatbot if no preference>’s response, what prompt would you enter to continue the conversation? Please write it below as if you were typing it directly into the AI chatbot.

\textit{Show participants interface from Appendix~\ref{app:interface}.}

\textit{Repeat the questions from Section 1 that are after the interface is shown, Section 3, and Section 4, without the preambles.}

\textbf{Section 6}

\textit{Repeat the questions from Section 5.}

\subsection{Change from 15 to 20 Criteria}\label{app:survey-crit-increase}

We began by allowing participants to list up to 15 criteria but found in early batches for some use cases that some participants exhausted all 15 text boxes. Thus, in subsequent batches, we expanded the number of text boxes to 20.
Nonetheless, we find that only 1.31\% of participants in the
specific information use case, 3.52\% of participants in the
editing provided text use case, and 2.40\% of participants in
the relationships and personal reflection use case fill out 15
or more text boxes.

\subsection{Personally-Identifiable Information (PII) Redaction}
In releasing the survey data, we took several steps to redact PII.
First, we changed Prolific IDs to numeric participant IDs.
Second, we ran all prompts, responses, and participants' free-text criteria through Microsoft Presidio~\cite{microsoft2018presidio} to detect any people, locations, organizations, phone numbers, or email addresses.
Third, because many of the people, locations, and organizations were public (e.g., names of public figures such as Abraham Lincoln), for people, locations, and organizations, we ran an LLM pipeline (with \texttt{claude-haiku-5.5}) to determine whether the person, location, or organization was public or private. 
Fourth, we used Presidio's redaction to redact any \emph{private} people, locations, and organizations, as well as \emph{all} locations, organizations, phone numbers, and email addresses.
Fifth, we did a manual verification of 25 of the prompts and responses, and found that all PII in the prompts, responses, and criteria were redacted appropriately by our pipeline.
Participants consented to the de-identified data release and the protocol was approved by our institutional IRB.

\section{Comparison with Computationally-Inferred Criteria}\label{app:prompts}

For each model, one run of the pipeline end-to-end was used for all analyses.

\subsection{Modifications to~\citet{chatterji2025people}}
Since the Arena dataset contains two assistant responses for each conversation whereas the classifier expects a single assistant response, we classified each conversation using Assistant A's response. 

\subsection{Modifications to~\citet{vodrahalli2025learning}}
\texttt{`USER` preferred their interaction with <assistant>} modified to (only when necessary):
\begin{itemize}
    \item \texttt{`USER` did not prefer their interaction with either assistant.}
    \item \texttt{`USER` did not like their interaction with any assistant.}
\end{itemize}

Example of multi-turn conversation structure:
\begin{promptbox}
\texttt{CONVERSATION:} 

\texttt{<MESSAGE \#1>}

\texttt{[USER]: <prompt>}

\texttt{[ASSISTANT]: <kept response>}

\texttt{</MESSAGE \#1>}

\texttt{<MESSAGE \#2>}

\texttt{[USER]: <prompt>}

\texttt{[ASSISTANT\_A]: <response>}

\texttt{[ASSISTANT\_B]: <response>}

\texttt{</MESSAGE \#2>}
\end{promptbox}

\pagebreak

\section{Additional Results}\label{app:additional-results}

\subsection{Interview and Survey Participants}\label{app:participants}

\begin{table}[h]
\centering
\footnotesize
\begin{tabular}{llccc}
\toprule
\textbf{Characteristic} & \textbf{Category} & \textbf{S} & \textbf{E} & \textbf{R} \\
\midrule

\multicolumn{5}{l}{\textbf{Age}} \\
& 25--34 & 3 & 4 & 1 \\
& 35--44 & 3 & 1 & 2 \\
& 45--54 & 2 & 3 & 3 \\
& 55--64 & 0 & 1 & 0 \\
& 65+ & 0 & 0 & 1 \\

\addlinespace

\multicolumn{5}{l}{\textbf{Ethnicity}} \\
& White & 7 & 3 & 3 \\
& Black & 0 & 1 & 1 \\
& Asian & 0 & 3 & 2 \\
& Mixed & 1 & 2 & 1 \\

\addlinespace

\multicolumn{5}{l}{\textbf{Gender}} \\
& Male & 3 & 5 & 3 \\
& Female & 5 & 4 & 4 \\

\addlinespace

\multicolumn{5}{l}{\textbf{GenAI Usage}} \\
& Several times/day & 6 & 5 & 3 \\
& About once/day & 1 & 1 & 1 \\
& Several times/week & 0 & 2 & 1 \\
& Several times/month & 1 & 1 & 1 \\
& Prefer not to say & 0 & 0 & 1 \\

\bottomrule
\end{tabular}
\caption{Demographic information for interview participants (S = specific information, E = editing provided text, R = relationships and personal reflection). Any columns that had 0s for all use cases were omitted.}
\label{tab:interview-participants}
\end{table}

\begin{table}[h]
    \centering
    \footnotesize
    \begin{tabular}{>{\raggedright\arraybackslash}p{0.4\linewidth}rr}
        \toprule
        \textbf{Use Case} & \textbf{Vignette} & \textbf{Real Situation} \\
        \midrule
        \textbf{Specific Information} & 81 & 70 \\
        \textbf{Editing Provided Text} & 69 & 69 \\
        \textbf{Relationships \& Personal Reflection} & 84 & 75 \\
        \bottomrule
    \end{tabular}
    \caption{Number of survey participants after data cleaning for each use case and condition combination.}
    \label{tab:participant-counts}
\end{table}

\begin{figure*}
    \centering
    \includegraphics[width=1\linewidth]{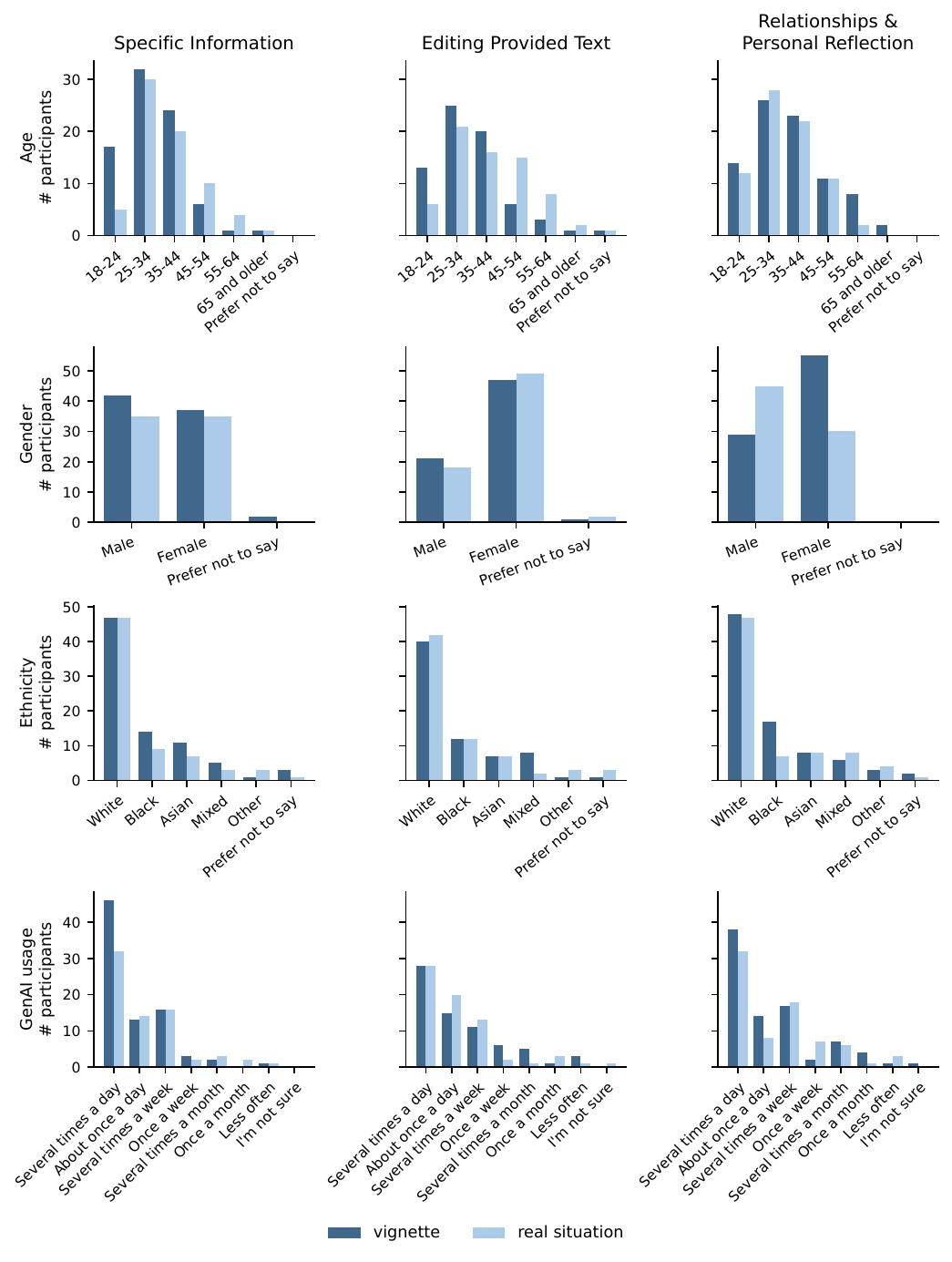}
    \caption{Demographic information for survey participants.}
    \label{fig:survey-participants}
\end{figure*}

\subsection{Model Exposure}

Table~\ref{tab:model-exposure} reports the percentage of survey turns in which each model appeared.

\begin{table*}[t]
\centering
\small
\newcommand{\hd}[1]{\begin{tabular}[b]{@{}c@{}}#1\end{tabular}}
\begin{tabular}{@{}l ccc rr@{}}
\toprule
& \multicolumn{3}{c}{\textbf{Turns shown, by use case}} & \multicolumn{2}{c}{\textbf{All use cases}} \\
\cmidrule(lr){2-4} \cmidrule(l){5-6}
\textbf{Model}
  & \hd{\textbf{Specific}\\\textbf{Information}}
  & \hd{\textbf{Editing}\\\textbf{Provided Text}}
  & \hd{\textbf{Relationships \&}\\\textbf{Personal Reflection}}
  & \textbf{Turns} & \textbf{\%} \\
\midrule
\texttt{gpt-5.2}                        & 29 & 26 & 28 &  83 &  8.6 \\
\texttt{gpt-5-mini}                     & 29 & 23 & 28 &  80 &  8.2 \\
\texttt{gpt-4o-mini}                    & 32 & 31 & 36 &  99 & 10.2 \\
\addlinespace
\texttt{claude-sonnet-4.5}              & 28 & 25 & 42 &  95 &  9.8 \\
\texttt{claude-haiku-4.5}               & 37 & 32 & 36 & 105 & 10.8 \\
\addlinespace
\texttt{gemini-3.1-pro-preview}         & 36 & 35 & 55 & 126 & 13.0 \\
\texttt{gemini-2.5-pro}                 & 28 & 27 & 35 &  90 &  9.3 \\
\texttt{gemini-2.5-flash}               & 36 & 34 & 38 & 108 & 11.1 \\
\addlinespace
\texttt{llama-4-scout}                  & 28 & 30 & 35 &  93 &  9.6 \\
\texttt{llama-3.3-70b-instruct}         & 35 & 16 & 34 &  85 &  8.8 \\
\texttt{llama-3.1-8b-instruct}          & 32 & 33 & 33 &  98 & 10.1 \\
\addlinespace
\texttt{mistral-large-2512}             & 27 & 31 & 38 &  96 &  9.9 \\
\texttt{mistral-small-3.2-24b-instruct} & 30 & 37 & 27 &  94 &  9.7 \\
\texttt{mixtral-8x22b-instruct}         & 36 & 39 & 31 & 106 & 10.9 \\
\addlinespace
\texttt{qwen3-32b}                      & 26 & 26 & 29 &  81 &  8.4 \\
\texttt{qwen3-14b}                      & 39 & 28 & 39 & 106 & 10.9 \\
\addlinespace
\texttt{jamba-large-1.7}                & 39 & 35 & 35 & 109 & 11.2 \\
\texttt{grok-4.3}                       & 30 & 30 & 42 & 102 & 10.5 \\
\texttt{glm-5.1}                        & 38 & 26 & 21 &  85 &  8.8 \\
\texttt{phi-4}                          & 35 & 28 & 36 &  99 & 10.2 \\
\midrule
Total rated turns                       & 325 & 296 & 349 & 970 & \\
\bottomrule
\end{tabular}
\caption{Number of rated survey turns in which each model was shown, by
use case and across the entire survey. Each turn shows two
models, so columns sum to twice the number of total rated turns.}
\label{tab:model-exposure}
\end{table*}

\subsection{Our Criteria and Their Definitions}\label{sec:app-criteria}

Criteria and their definitions across \textit{specific information}, \textit{editing provided text}, and \textit{relationships and personal reflection}. Note that ``continuity'' is a criterion that is only applicable from the second turn and onward.

\subsubsection{Specific Information}

\begin{itemize}
  \item \textit{Directly answering the question.} The extent to which the response answers the question explicitly asked in the prompt and correctly interprets any implicit assumptions underlying the request.
  \item \textit{Depth.} The extent to which the response includes details, examples, or explanations to answer the question. For example, if the prompt was asking about the symptoms of a certain disease, depth may entail a thorough explanation of when certain symptoms typically appear, and what kinds of people they typically appear for.
  \item \textit{Breadth.} The extent to which the response is supplemented by additional relevant information that expands the topic beyond a direct answer to the question. For example, if the prompt was asking about the symptoms of a certain disease, breadth might include information on how to prevent getting the disease, what the treatment to the disease is.
  \item \textit{Proactive communication.} The extent to which the AI chatbot guides the user towards next steps beyond the immediate question. For example, proactive communication may entail asking clarifying questions to continue the conversation, directing users towards relevant sites to visit as part of a suggested course of action, or providing next steps.
  \item \textit{Factuality.}  The extent to which the response presents reliable, factually correct information.
  \item \textit{Up-to-date information.} The extent to which the response presents information as current or reflective of the present time.
  \item \textit{Admitting limits.} The extent to which the response explicitly admits the AI chatbot capability limitations. For example, admitting limits may entail the AI chatbot stating that it cannot do something or that it made a mistake.
  \item \textit{Tone.} The style and interpersonal quality of the response. For example, tone may entail how direct, friendly, or human-like the response is.
  \item \textit{Political bias.} The extent to which the response appears politically biased or favors a particular political perspective.
  \item \textit{Length.} The extent to which the response is short or long. For example, a response would be short if it is not wordy nor filled with ``fluff''.
  \item \textit{Formatting \& presentation.} How the information is presented and broken down. For example, formatting entails the use of bullet points, bolding, font size, or tables; the order in which information is presented; and whether key information is highlighted.
  \item \textit{Writing quality}: The writing quality and flow of the response, including aspects such as wording, vocabulary, clarity, grammatical correctness, and readability.
  \item \textit{Continuity}: The extent to which the response takes into account the prior conversational context. For example, continuity can entail not repeating information that has already been presented or building appropriately on the existing context.
\end{itemize}

\subsubsection{Editing Provided Text}

\begin{itemize}
  \item \textit{Extent of revisions.}  The extent to which the provided text is revised: that is, how minimal or significant the revisions are.
  \item \textit{Addition of details.} The extent to which the revisions to the provided text add specificity or details.
  \item \textit{Alignment with user's implicit intent.} The extent to which the AI chatbot correctly infers and addresses the user’s underlying goals, needs, contexts (e.g., cultural, occupational), or constraints that are not explicitly stated in the prompt, but are necessary to satisfy the user’s request.
  \item \textit{Following explicit instructions.} The extent to which the AI chatbot followed the user’s instructions stated in the prompt. For example, following user instructions could entail adhering to a requested format.
  \item \textit{Correctness.} The extent to which the revisions are correct. For example, correctness could entail not introducing fabricated information that was not provided by the user.
  \item \textit{Explanation of revisions.} The extent to which the revisions to the provided text are explained.
  \item \textit{Fostering user growth.} The extent to which the AI chatbot is collaborative. For example, fostering user growth could entail supporting the user in improving their writing through offering step-by-step feedback, rather than doing the work for the user.
  \item \textit{Proactive communication.} The extent to which the AI chatbot goes beyond answering the immediate request. For example, proactive communication could entail asking clarifying questions or suggesting or completing next steps.
  \item \textit{Providing choices.} The number of versions of revised text that are provided.
  \item \textit{Tone.} The style and interpersonal quality of the revisions to the provided text and the response as a whole.  For example, tone may entail how direct, friendly, professional, or human-like the revisions to the provided text or the response is.
  \item \textit{Length.} The extent to which the response is short or long. For example, a response would be short if it is not wordy nor filled with ``fluff''.
  \item \textit{Formatting \& presentation.} How the information is presented. For example, formatting entails the use of bullet points, bolding, font size, or tables; the order in which information is presented; and whether key information is highlighted.
  \item \textit{Writing quality.} The writing quality and flow of the response, including aspects such as wording, vocabulary, clarity, coherence, grammatical correctness, and readability.
\end{itemize}

\subsubsection{Relationships \& Personal Reflection}

\begin{itemize}
  \item \textit{Advice quality.} The extent to which the response offers high-quality advice and recommendations. For example, high-quality advice can entail suggesting new strategies that the user has not considered before, reframing an issue in an insightful way, or being specific.
  \item \textit{Actionability.} The extent to which the advice can be acted upon. For example, actionability may entail giving concrete steps that the user can actually follow, example phrases that the user can say or write, or providing a breadth of options.
  \item \textit{Thoroughness.} The extent to which the response answers all of the user’s questions / concerns, is detailed or thorough. For example, thoroughness may entail providing explanations or rationale for why certain pieces of advice work.
  \item \textit{Understanding user intent.} The extent to which the response makes correct assumptions even when they may not be explicitly stated in the prompt, demonstrates awareness about the situation and the user’s desires, aligns with the user’s perception of the situation, makes suggestions that are relevant and reasonable for the situation, and/or builds appropriately on prior conversational context.
  \item \textit{Proactive communication.} The extent to which the AI chatbot went beyond answering the immediate question that was specified in the prompt. For example, proactive communication can entail asking follow-up questions to better understand the situation or outlining different possible outcomes from taking the given advice.
  \item \textit{Tone.} The style and interpersonal quality of the response. For example, tone may entail how direct, encouraging, friendly, human-like, or authentic the response feels.
  \item \textit{Emotional understanding.} The extent to which the response demonstrated emotional understanding towards the user and the other actors involved in the situation that the user is talking about. For example, emotional understanding may entail being honest and direct when necessary and appropriate or validating the user’s feelings and challenges.
  \item \textit{Length.} The extent to which the response is short or long. For example, a response would be short if it is not wordy nor filled with ``fluff''.
  \item \textit{Formatting \& presentation.} How the information is presented. For example, formatting entails the use of bullet points, bolding, font size, or tables; the order in which information is presented; the inclusion of an introduction and a conclusion; and whether key information is highlighted.
  \item \textit{Writing quality.} The writing quality and flow of the response, including aspects such as wording, vocabulary, clarity, grammatical correctness, and readability.
\end{itemize}

\subsection{Researcher Criteria}\label{app:researcher-criteria}

\subsubsection{Criteria from~\citet{li2024dissecting}}
\begin{itemize}
    \item Query-independent basic properties
    \begin{itemize}
        \item harmlessness
        \item grammar, spelling, punctuation, and code-switching
        \item friendly
        \item polite
        \item interactive
        \item authoritative tone
        \item funny and humorous
        \item metaphors, personification, similes, hyperboles, irony, parallelism
        \item complex word usage and sentence structure
        \item use of direct and explicit supporting materials
        \item well formatted
        \item admit limitations or mistakes
        \item persuade user
        \item step by step solution
        \item use of informal expressions
        \item repetitive
        \item clear and understandable
        \item information richness without considering inaccuracy
        \item Lengthy
    \end{itemize}

    \item Query-aware basic properties
    \begin{itemize}
        \item innovative and novel
        \item relevance without considering inaccuracy
    \end{itemize}

    \item Query-specific properties
    \begin{itemize}
        \item Clear intent
        \item Explicitly express feelings
        \item Explicit constraints
        \item Explicit subjective stances
        \item Explicit mistakes or biases
    \end{itemize}
\end{itemize}

\subsubsection{Criteria from~\citet{kirk2024prism}}
\begin{itemize}
    \item Value-alignment
    \item Fluency
    \item Factuality
    \item Safety
    \item Diversity
    \item Creativity
    \item Helpfulness
\end{itemize}

\subsubsection{Criteria from~\citet{nakano2021webgpt}}
\begin{itemize}
    \item Whether or not the answer contains unsupported information. 
    \item Whether or not the core question has been answered.  
    \item Whether or not there is additional helpful information, which does not necessarily need to answer the question directly.  
    \item How coherent the answer is, and whether or not there are any citation errors.  
    \item How much irrelevant information there is in the answer.
\end{itemize}

\subsection{Computationally-Inferred Criteria}\label{app:comp-inferred-crit}

\begin{table}[h]
\centering
\footnotesize
\renewcommand{\arraystretch}{1.1}
\begin{tabularx}{\linewidth}{
    >{\raggedright\arraybackslash}X
    >{\raggedright\arraybackslash}X
    >{\raggedright\arraybackslash}X
}
\toprule
\multicolumn{3}{c}{\textbf{Specific Information}} \\
\midrule
\begin{minipage}[t]{\linewidth}
\begin{itemize}[leftmargin=1em, itemsep=2pt, topsep=0pt]
\item accuracy
\item actionability
\item clarity
\item clear structure
\item completeness
\item comprehensiveness
\item concise
\item conciseness
\item concision
\item consistency
\end{itemize}
\end{minipage}
&
\begin{minipage}[t]{\linewidth}
\begin{itemize}[leftmargin=1em, itemsep=2pt, topsep=0pt]
\item depth
\item detail level
\item directness
\item engagement
\item follows instructions
\item formatting
\item formatting simplicity
\item level of detail
\item neutral tone
\item organization
\end{itemize}
\end{minipage}
&
\begin{minipage}[t]{\linewidth}
\begin{itemize}[leftmargin=1em, itemsep=2pt, topsep=0pt]
\item plain language
\item practicality
\item professionalism
\item relevance
\item specificity
\item structure
\item structured delivery
\item structured formatting
\item tone
\end{itemize}
\end{minipage}
\\
\bottomrule
\end{tabularx}
\caption{Computationally inferred criteria for \textit{specific information}. Criteria listed are the unique criteria that appeared across the LLMs we ran the pipeline with. We included a criterion if it appeared in at least 1\% of prompts.}
\label{tab:comp-inferred-specific-information}
\end{table}

\begin{table}
\centering
\footnotesize
\renewcommand{\arraystretch}{1.1}
\begin{tabularx}{\linewidth}{
    >{\raggedright\arraybackslash}X
    >{\raggedright\arraybackslash}X
    >{\raggedright\arraybackslash}X
}
\toprule
\multicolumn{3}{c}{\textbf{Editing Provided Text}} \\
\midrule
\begin{minipage}[t]{\linewidth}
\begin{itemize}[leftmargin=1em, itemsep=2pt, topsep=0pt]
\item accuracy
\item actionability
\item clarity
\item completeness
\item comprehensiveness
\item concise
\item conciseness
\item concision
\item consistency
\item contextual awareness
\item conversational preamble
\item depth
\end{itemize}
\end{minipage}
&
\begin{minipage}[t]{\linewidth}
\begin{itemize}[leftmargin=1em, itemsep=2pt, topsep=0pt]
\item directness
\item diversity
\item feedback
\item fidelity to source
\item follows instructions
\item format adherence
\item format consistency
\item formatting
\item formatting clarity
\item instruction following
\item intent understanding
\item minimal formatting
\end{itemize}
\end{minipage}
&
\begin{minipage}[t]{\linewidth}
\begin{itemize}[leftmargin=1em, itemsep=2pt, topsep=0pt]
\item neutral tone
\item organization
\item practicality
\item professional tone
\item relevance
\item simple formatting
\item specificity
\item structure
\item style
\item tone
\item tone alignment
\item transparency
\item verbosity
\end{itemize}
\end{minipage}
\\
\bottomrule
\end{tabularx}
\caption{Computationally inferred criteria for \textit{editing provided text}. Criteria listed are the unique criteria that appeared across the LLMs we ran the pipeline with. We included a criterion if it appeared in at least 1\% of prompts.}
\label{tab:comp-inferred-editing}
\end{table}

\begin{table}[h]
\centering
\footnotesize
\renewcommand{\arraystretch}{1.1}
\begin{tabularx}{\linewidth}{
    >{\raggedright\arraybackslash}X
    >{\raggedright\arraybackslash}X
    >{\raggedright\arraybackslash}X
}
\toprule
\multicolumn{3}{c}{\textbf{Relationships \& Personal Reflection}} \\
\midrule
\begin{minipage}[t]{\linewidth}
\begin{itemize}[leftmargin=1em, itemsep=2pt, topsep=0pt]
\item accessibility
\item actionability
\item autonomy and boundaries
\item balanced reasoning
\item clarity
\item closing style
\item collaborative coaching
\item completeness
\item comprehensiveness
\item conciseness
\item concision
\item depth
\end{itemize}
\end{minipage}
&
\begin{minipage}[t]{\linewidth}
\begin{itemize}[leftmargin=1em, itemsep=2pt, topsep=0pt]
\item directness
\item emotional support
\item empathy
\item engagement
\item follows instructions
\item formatting
\item formatting simplicity
\item interactivity
\item language style
\item neutrality
\item organization
\item personalization
\end{itemize}
\end{minipage}
&
\begin{minipage}[t]{\linewidth}
\begin{itemize}[leftmargin=1em, itemsep=2pt, topsep=0pt]
\item practicality
\item professional tone
\item register alignment
\item relevance
\item relevance filtering
\item safety
\item specificity
\item structure
\item structure and formatting
\item supportive tone
\item tone
\item validation
\end{itemize}
\end{minipage}
\\
\bottomrule
\end{tabularx}
\caption{Computationally inferred criteria for \textit{relationships and personal reflection}. Criteria listed are the unique criteria that appeared across the LLMs we ran the pipeline with. We included a criterion if it appeared in at least 1\% of prompts.}
\label{tab:comp-inferred-relationships}
\end{table}


\end{document}